\documentclass{article}

\usepackage{microtype}
\usepackage{graphicx}
\usepackage{subcaption}
\usepackage{booktabs} 

\usepackage{hyperref}

\usepackage[algo2e,ruled,vlined,linesnumbered,noend]{algorithm2e}
\SetKw{Return}{return}
\DontPrintSemicolon

\usepackage[preprint]{icml2027}

\usepackage{amsmath}
\usepackage{amssymb}
\usepackage{mathtools}
\usepackage{amsthm}
\usepackage{enumitem}
\usepackage{multirow}

\usepackage{xcolor}
\usepackage{tcolorbox}

\definecolor{venuebg}{HTML}{D4ECF8}
\newtcbox{\venuebox}{on line,
  boxrule=0pt,
  colback=venuebg,
  colframe=gray!15,
  arc=1.5pt,
  left=2pt,right=2pt,top=1pt,bottom=1pt,
  boxsep=0pt}
  
\newcommand{\venuetag}[1]{\hspace{0.0em}{\scriptsize\venuebox{\textcolor{black!80}{#1}}}}

\usepackage[capitalize,noabbrev]{cleveref}

\definecolor{MyCustomBlue}{HTML}{3389DA}
\definecolor{MyCustomPink}{HTML}{EE4F89}
\definecolor{CustomBlue}{HTML}{2643CF}
\definecolor{rowblue}{HTML}{E0F7FA}
\definecolor{qualitycream}{HTML}{FFF5E8}
\definecolor{qualitypink}{HTML}{F8E5ED}
\definecolor{qualityblue}{HTML}{E0F4FC}
\definecolor{qualitygreen}{HTML}{E8F3E3}

\hypersetup{
    citecolor=MyCustomBlue,
    linkcolor=MyCustomPink,
    urlcolor=CustomBlue
}

\theoremstyle{plain}
\newtheorem{theorem}{Theorem}[section]
\newtheorem{proposition}[theorem]{Proposition}

\theoremstyle{definition}

\theoremstyle{remark}

\newcommand{\resultbest}[1]{%
  \begingroup\setlength{\fboxsep}{1.2pt}%
  \hspace{-1.2pt}\raisebox{0pt}[0pt][0pt]{\colorbox{red!15}{\textbf{#1}}}\hspace{-1.2pt}%
  \endgroup}
\newcommand{\resultsecond}[1]{%
  \begingroup\setlength{\fboxsep}{1.2pt}%
  \hspace{-1.2pt}\raisebox{0pt}[0pt][0pt]{\colorbox{orange!18}{\textit{#1}}}\hspace{-1.2pt}%
  \endgroup}

\usepackage{tikz}
\newcommand{\circnum}[1]{%
  \tikz[baseline=(char.base)]{
    \node[shape=circle, fill=black, text=white,
          inner sep=0.9pt, font=\scriptsize\sffamily\bfseries] (char) {#1};
  }%
}

\usepackage{xurl}
\usepackage[textsize=tiny]{todonotes}

\icmltitlerunning{PRELUDE: Feedback-Aware Recursive Self-Improvement}

\newcommand{\method}{\textsc{Prelude}}

\newcommand{\KL}{D_{\mathrm{KL}}}

\begin{document}

\twocolumn[
\icmltitle{Learning Dynamics for Feedback-Aware Recursive Self-Improvement}
\icmlsetsymbol{equal}{*}
\begin{icmlauthorlist}
\icmlauthor{Xinrui Chen}{hias}
\icmlauthor{Feihu Che}{hias}
\icmlauthor{Ou Wu}{hias}
\icmlauthor{Yi Du}{hias}
\end{icmlauthorlist}

\icmlaffiliation{hias}{Hangzhou Institute for Advanced Study, University of Chinese Academy of Sciences, Hangzhou, China}


\icmlkeywords{recursive self-improvement, learning dynamics, sensitivity analysis, self-training}
\vskip 0.3in]

\begingroup
\makeatletter
\let\@footnotetext\H@@footnotetext
\makeatother
\printAffiliationsAndNotice{Work in progress.}
\endgroup

\begin{abstract}
Language models can improve by repeatedly generating and learning from verified solutions. In this parameter-level recursive self-improvement (RSI) loop, each updated learner generates the next round's supervision. Budgeted update selection must account for feedback between learners and their material: immediate or shared material evaluation can miss it, while exhaustive evaluation duplicates training. We introduce \method, which uses learning dynamics to propagate learner and material effects along one shared reference continuation, predict future performance, and continue at most one alternative. We prove first-order ranking reversals with entirely correct solutions and derive error bounds certifying optimal selection in an explicit softmax self-training family. A cost criterion characterizes savings over exhaustive evaluation. At matched total compute budgets across seven mathematical reasoning benchmarks on Qwen3-4B-Base and OLMo-3-7B-Base, \method-RFT improves cumulative accuracy gain ($\sum\Delta$) over Iterative RFT by $28.37$ and $21.98$ percentage points, while \method-GRPO improves $\sum\Delta$ over GRPO by $34.99$ and $31.28$ percentage points.
\end{abstract}

\section{Introduction}

Large language models can improve by training on their own generated responses, using correctness verification or model feedback to construct supervision~\citep{zelikman2022star,singh2024rest,yuan2024selfrewarding}. In parameter-level recursive self-improvement (RSI), each updated model generates verified material for its own subsequent training~\citep{taskcentric2026}. The model thus serves three roles: a solver of current tasks, a generator of future supervision, and a learner that must benefit from it. This raises a fundamental question: \textbf{\emph{What makes an update valuable for future learning when it also shapes the supervision the model learns from?}}

\begin{figure}
    \centering
    \includegraphics[width=\linewidth]{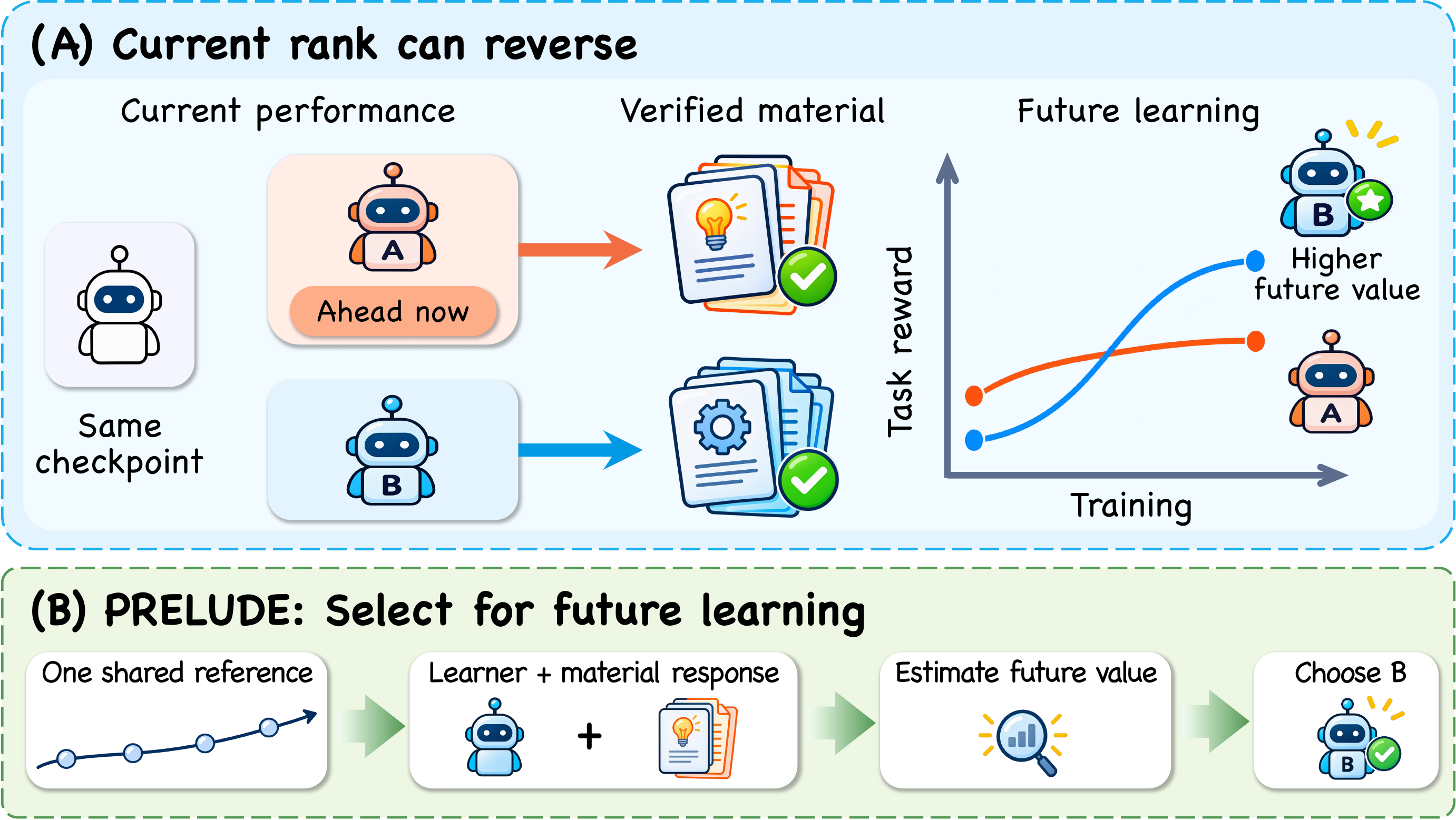}
    \vspace{-0.22in}
    \caption{PRELUDE: Selecting updates for future learning.}
    \label{fig:teaser}
    \vspace{-0.2in}
\end{figure}

Consider two updates from the same checkpoint (Fig.~\ref{fig:teaser}). One achieves higher immediate accuracy, yet the other overtakes it after each trains on its own verified material under the same budget. Even for identical prompts, candidates can generate different distributions over correct solutions with distinct training effects~\citep{joshi2026learning}. The benefit of a given solution also depends on the learner's state. In RSI, each update shapes both the learner and its future supervision. \textbf{\emph{Comparing candidates on a shared verified pool isolates learner differences while omitting the feedback from the material each would generate.}}

Prior work uses learning feedback to optimize self-edits~\citep{zweiger2025seal,cheong2026search} and synthetic curricula~\citep{soar2026,cpmobius2026}. Evaluations of verified self-updates reveal discrepancies between immediate and post-continuation performance across model backbones~\citep{padala2026thirdeye}. Evaluating each candidate on its own material, however, requires a separate continuation. Costs grow with candidate count and training horizon. The challenge is to estimate the joint effect of learner state and self-generated supervision on future performance within a limited evaluation budget.

\textbf{\emph{We introduce PRELUDE, a selector that predicts each candidate's future learning value under its own generated material along a single shared reference continuation.}} Brief interventions on a common checkpoint produce distinct learners, each generating its own verified pool under common default settings. Along the default continuation, \method\ propagates initial learner-state shifts and material-induced update shifts through optimizer-state transport and sparse material probes, scoring all candidates with one shared terminal reward gradient. At most one alternative undergoes full continuation and an independent reward check before the committed model supplies both the learner and the material generator for the next RSI window.

We characterize when material feedback changes update selection. \textbf{\emph{We prove entirely correct material can reverse first-order rankings between arbitrarily close candidates under shared- versus own-material continuation.}} Error bounds cover approximate transport, material sampling, and terminal reward estimation. Relating these bounds to candidate gains and ranking gaps yields conditions for reliable selection and certifies the optimal candidate in an explicit softmax self-training family. A cost criterion identifies when screening saves computation over exhaustive evaluation.

We examine material feedback via matched-parent diagnostics and evaluate mathematical reasoning across seven benchmarks in both verified self-training and online RLVR under matched total compute budgets. On Qwen3-4B-Base and OLMo-3-7B-Base, \method-RFT improves cumulative accuracy gain ($\sum\Delta$ above pretraining) over Iterative RFT by $28.37$ and $21.98$ percentage points (surpassing SEAL by $10.95$ and $10.77$ points), while \method-GRPO improves $\sum\Delta$ over GRPO by $34.99$ and $31.28$ percentage points (surpassing NFT by $18.81$ and $16.10$ points). These GPU-hour budgets account for generation, verification, candidate construction, probing, scoring, confirmation, and training across all executed branches.

Our contributions are:
\begin{itemize}[leftmargin=*, nosep]
    \item We formalize finite-horizon update selection in RSI by jointly accounting for learner state and self-generated supervision, and characterize the selection loss from ignoring material feedback.
    \item We introduce \method, estimating learner and material responses through sparse probes, optimizer-state transport, and shared reward scoring along one reference continuation, with at most one alternative continuation.
    \item We prove first-order ranking reversals with entirely correct material and establish conditions for reliable selection, including optimal selection in an explicit self-training family and computational savings over exhaustive evaluation.
\end{itemize}

\section{Related Work}
\label{sec:related_work}

\textbf{Self-generated supervision and autonomous improvement.}
Verified self-training builds supervision from model-generated responses through correctness checks or feedback \citep{zelikman2022star,singh2024rest,taskcentric2026}. Its effectiveness depends on model competence and the learning effects of accepted solutions, which may differ even among correct ones \citep{joshi2026learning}. Feedback-driven and self-play methods improve supervision via pseudo-label refinement, uncertainty- or learnability-guided task co-evolution, and bandit-based adaptive curricula \citep{mpl2021,zhao2025absolute,chen2026sec,soar2026,cpmobius2026,mass2026}; self-editing methods use downstream learning feedback to optimize training data and update strategies \citep{zweiger2025seal,cheong2026search}. System-level frameworks orchestrate workflows, skills, and schedules across data, scaffolds, and weights \citep{du2026rsimaster,zhang2026rsiflow,tan2026metarsi}, while MASS realizes parameter-level RSI from self-generated multi-agent trajectories \citep{lee2026recursive}. Rather than advancing one path or scoring candidates on shared data by immediate utility, \method\ selects updates by future learning value under their own verified material.

\textbf{Future learning and model-dependent data.}
Research evaluates optimization decisions through learning effects, using lookahead objectives, short trials, and feedback-based assessment \citep{shorthorizon2018,firepbt2021,bmg2022,revelation2026,huang2026try}. Across verified self-updates, multi-stage SFT, and SFT-to-RL, immediate performance frequently misaligns with learning potential, inducing rank reversals after continuation \citep{padala2026thirdeye,yang2026longterm,li2026ready}. Methods design supervision for predicted learner responses and outcomes \citep{du2022future,bopsd2026,nearfuture2026}. Beyond fixed-data lookahead, performative prediction, learner-dependent sampling, and self-consuming loops examine update-induced distribution and optimization shifts \citep{samplingmetarl2018,perdomo2020performative,perfgd2021,statefulperfgd2022,gerstgrasser2024collapse,liu2026rlif}, linking future learning value to learner--data feedback.

\textbf{Learning dynamics and efficient response estimation.}
Differentiation through iterative optimization links training decisions to downstream objectives; forward sensitivities and approximate unrolling support efficient long-horizon estimates \citep{maclaurin2015hyper,forwardreverse2017,longhorizon2021}. Trajectory-based attribution tracks gradients and optimizer states to characterize data influence across training stages \citep{pruthi2020tracin,xia2024less,bae2024training,xu2026training}. Other compute-limited methods predict fine-tuning and adaptation outcomes using capability probes, scaling-law or learning-curve extrapolation, and proxies from dataset descriptors and short-run training signals \citep{zhu2022probing,lin2024rectified,zeng2025lensllm,wang2025cosmos,luo2026tuneahead}. Unlike these fixed-data estimators, \method\ jointly propagates learner-state, optimizer, and material responses along one reference continuation.

\section{When Verified Material Changes Decisions}
\label{sec:setting}

\begin{figure*}[t]
\centering
\includegraphics[width=\textwidth]{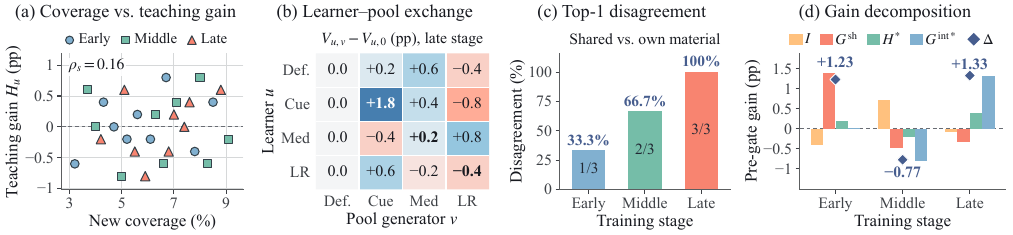}
\vspace{-0.2in}
\caption{Verified-material feedback in update selection. (a) New prompt coverage vs.\ teaching gain for the default learner. (b) Learner--pool exchanges. (c) Top-1 disagreement under shared and own material. (d) Nominee gain decomposition.}
\label{fig:feedback_diagnostics}
\vspace{-0.1in}
\end{figure*}

Two models can solve the same problems equally often yet generate different solutions. When does this difference change which update we should choose?

\subsection{Learning Setup and Selection Objective}

Let $z=(\theta,m,v)$ denote the learner and optimizer state and $\mathcal U=\{u_0,\ldots,u_{M-1}\}$ a fixed rule family with default $u_0$. From a common checkpoint, source pool $D$, and history $H$, each rule $u$ yields $z_0^u=\mathcal T_b(z,D,H;u)$ in $b$ steps. Each candidate generates a verified pool $D^u$ on common prompts and trains on this fixed pool for $K$ default steps.
\begin{equation}
z_{k+1}^u=\Phi_k(z_k^u;D^u),\qquad \Delta_u=V(z_K^u)-V(z_K^0).
\label{eq:value}
\end{equation}
$K$ is independent of $b$. Here $V$ is expected held-out verifier reward under a common evaluation policy (Sec.~\ref{sec:reward_score}). In $\Delta_u=I_u+L_u$, the two terms measure immediate gain and excess learning relative to the default.
\begin{equation}
\begin{aligned}
I_u&=V(z_0^u)-V(z_0^0),\\
L_u&=[V(z_K^u)-V(z_0^u)]-[V(z_K^0)-V(z_0^0)].
\end{aligned}
\label{eq:learning_gain}
\end{equation}

In the matched-parent diagnostics (Fig.~\ref{fig:feedback_diagnostics}(a,b)), new coverage correlates weakly with teaching gain for the default learner ($\rho_s=0.16$). Switching to the same pool raises one learner's reward by $1.8$\,pp but lowers another's by $0.4$\,pp. The value of a pool depends on who learns from it.

\subsection{Correct Material Can Reverse Rankings}

Let $\mathcal P_\phi$ denote the verified-pool distribution and $U_K(z,D)$ the expected utility after $K$ steps on $D$. For learner $z_0(u)$, compare pools from $\phi(u)$ and the default $\phi_0=\phi(u_0)$:
\begin{equation}
\begin{aligned}
F^{\rm rec}(u)&=\mathbb E_{D\sim\mathcal P_{\phi(u)}}[U_K(z_0(u),D)],\\
F^{\rm sh}(u)&=\mathbb E_{D\sim\mathcal P_{\phi_0}}[U_K(z_0(u),D)].
\end{aligned}
\end{equation}
Let $u_{\rm rec}^*$ and $u_{\rm sh}^*$ maximize the respective objectives over $\mathcal U$ with fixed tie-breaking. Ignoring feedback incurs regret $\mathcal R_{\rm fb}=F^{\rm rec}(u_{\rm rec}^*)-F^{\rm rec}(u_{\rm sh}^*)$. A challenger overtakes $u_{\rm sh}^*$ when its advantage in $B=F^{\rm rec}-F^{\rm sh}$ exceeds its shared-pool deficit (Appendix~\ref{app:ranking}).

\begin{proposition}[Finite-horizon fixed-pool feedback]
\label{prop:fixed_pool_feedback}
For a differentiable path $u\mapsto(z_0(u),\phi(u))$, set $J_\phi=D_u\phi(u_0)$ and $S_{\phi_0}(D)=\nabla_\phi\log\mathcal P_\phi(D)|_{\phi_0}$. Assume common support, square-integrable scores, and valid differentiation under the expectations. For $D\sim\mathcal P_{\phi_0}$,
\begin{equation}
\nabla B(u_0)=J_\phi^\top\operatorname{Cov}\!\left(S_{\phi_0}(D),U_K(z_0^0,D)\right).
\label{eq:fixed_pool_feedback}
\end{equation}
If the Hessian of $B$ is locally bounded, the error in linearizing $B$ at $u_0$ is $O(\|u-u_0\|^2)$.
\end{proposition}

At $u_0$, the learner derivatives cancel, leaving only the shift in the pool distribution~\citep{perdomo2020performative}. This shift can affect rankings at first order even when its expected interaction with the learner is second order (Appendix~\ref{app:ranking}).

\begin{proposition}[First-order ranking reversal]
\label{prop:verified_reversal}
There exists a smooth softmax path $\theta(t)$ along which two learners have equal success probabilities on the same prompt,
\begin{equation}
Q(\theta(t))=Q(\theta(-t))=\frac35,
\label{eq:equal_success}
\end{equation}
yet one population SFT step on correct data alone gives
\begin{equation}
\begin{aligned}
F^{\rm sh}(t)-F^{\rm sh}(-t)&=c_{\rm sh}t+O(t^2),\\
F^{\rm rec}(t)-F^{\rm rec}(-t)&=-c_{\rm rec}t+O(t^2),
\end{aligned}
\label{eq:first_order_reversal}
\end{equation}
where $c_{\rm sh},c_{\rm rec}>0$. The rankings therefore reverse for all sufficiently small $t>0$.
\end{proposition}

The construction varies the relative frequencies of two correct answers at fixed accuracy (Appendix~\ref{app:verified_reversal}).

The two rules disagree in $6/9$ matched windows, including $1/3$ early and $3/3$ late (Fig.~\ref{fig:feedback_diagnostics}(c,d)). Switching to their own pools lifts late-stage nominees by $1.73$\,pp, turning a $0.40$\,pp deficit into a $1.33$\,pp gain over default. \mbox{\method} estimates learner and material effects along one shared reference continuation.

\begin{figure*}[t]
\centering
\includegraphics[width=\linewidth]{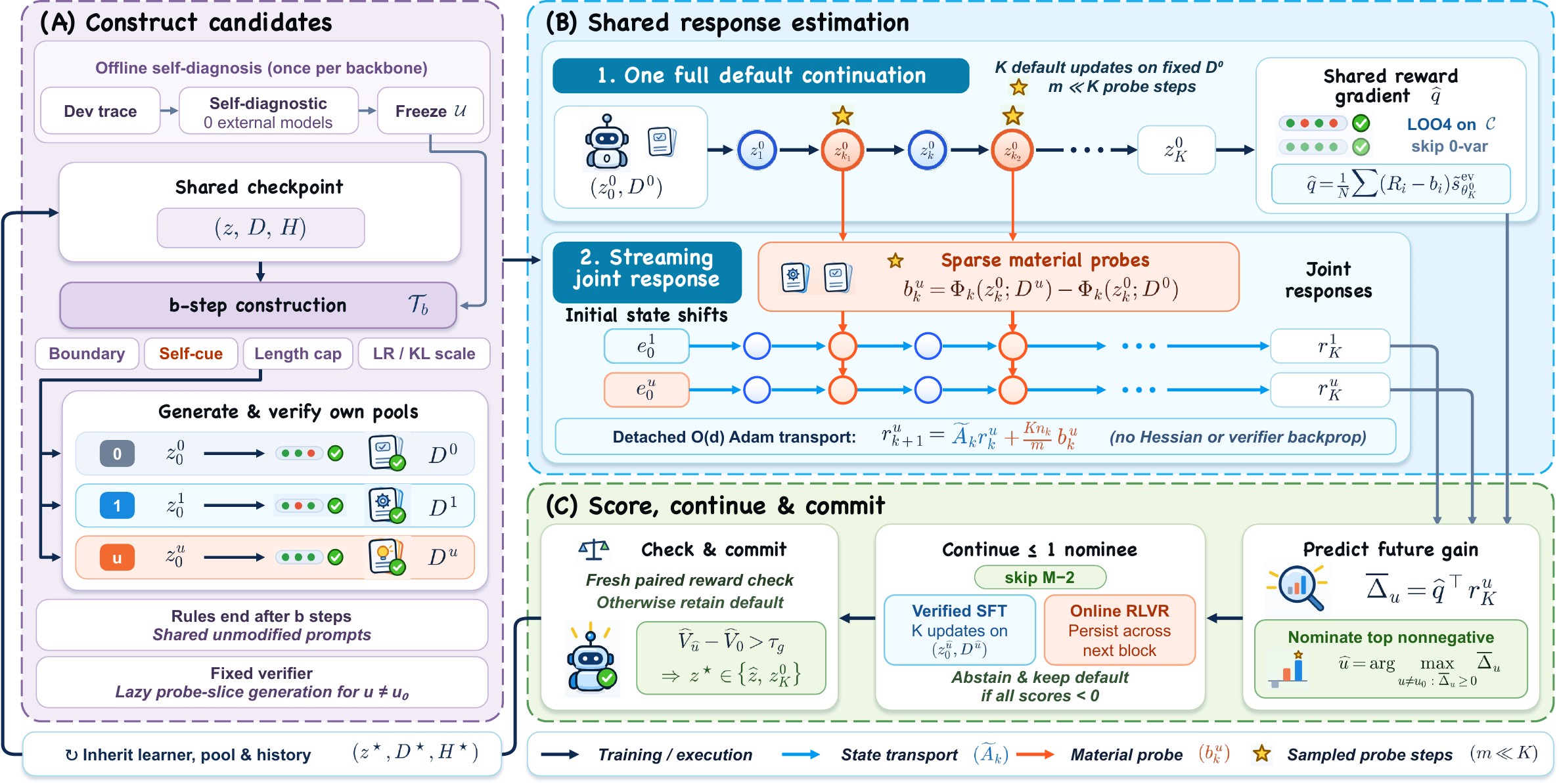}
\vspace{-0.25in}
\caption{Overview of PRELUDE. (A) Construct candidate learners and their verified pools. (B) Jointly estimate learner and material effects along a single reference continuation. (C) Score candidates, continue at most one alternative, and independently verify its gain.}
\label{fig:my_label}
\vspace{-0.1in}
\end{figure*}

\section{PRELUDE: Streaming Joint Response}
\label{sec:method}

PRELUDE estimates how each intervention changes the learner and its training material along one shared reference trajectory. Given a training protocol and frozen candidate set, it exposes two controls. The \emph{probe budget} $m$ limits feedback measurements per alternative. The \emph{confirmation threshold} $\tau_g$ sets the gain required to replace the default.

\subsection{Candidate Interventions and Material Generation}
\label{sec:candidate_design}

From a common checkpoint $z$, each alternative $u\in\mathcal U\setminus\{u_0\}$ (default $u_0$ denoted by superscript $0$) applies one bounded student-trace intervention for $b=4$ construction updates: history-weighted sampling, a verification cue, length control, or learning-rate and anchor-KL scaling (Appendix~\ref{app:candidate_protocol}). In verified self-training, interventions then end; each learner $z_0^u$ generates pool $D^u$ under shared prompts, decoding, and verification before $K=T-b$ default continuation steps of a $T$-step block. In online RLVR, construction and reference continuation each use one rollout batch ($K=B_{\rm rollout}/B_{\rm opt}$ updates), and a confirmed regime persists until the next decision or training ends. The fixed-pool derivation below concerns verified self-training.

\subsection{One Reference, Two Response Channels}

Let $z_k^u$ contain the parameters and optimizer state after $k$ continuation steps. The displacement $e_k^u=z_k^u-z_k^0$ decomposes exactly as
\begin{equation}
\begin{aligned}
e_{k+1}^u&=\underbrace{\Phi_k(z_k^u;D^u)-\Phi_k(z_k^0;D^u)}_{\text{learner-state response}}\\
&\quad+\underbrace{\Phi_k(z_k^0;D^u)-\Phi_k(z_k^0;D^0)}_{\text{material response }b_k^u}.
\end{aligned}
\label{eq:exact_response}
\end{equation}
With $A_k=\partial_z\Phi_k(z_k^0;D^0)$, local expansion gives
\begin{equation}
e_{k+1}^u=A_ke_k^u+b_k^u+\rho_k^u,
\label{eq:response_remainder}
\end{equation}
where $\rho_k^u$ collects nonlinear and state--material interaction terms. Paired probes measure $b_k^u$ by switching pools at the same reference state, avoiding differentiation through decoding or verification (Appendix~\ref{app:moved_formulation}).

\subsection{Streaming Joint Response Estimation}

Fixing $g_k^0=g_k(\theta_k^0;D^0)$ in $\Phi_k(z;D)=\Psi_k(z,g_k(\theta;D))$ yields $\widetilde A_k=\partial_z\Psi_k(z_k^0,g_k^0)$, propagating Adam state shifts without curvature in $O(d)$ time and space per candidate-step ($d$ trainable parameters; Appendix~\ref{app:optimizer}). The dense response obeys
\begin{equation}
\widetilde e_{k+1}^u=\widetilde A_k\widetilde e_k^u+b_k^u,\qquad \widetilde e_0^u=e_0^u.
\label{eq:cheapresponse}
\end{equation}
We share a schedule of $m$ probes across alternatives. Let $n_k$ count probes assigned to step $k$, with $\sum_{k=0}^{K-1}n_k=m$. We evaluate $b_k^u$ only when $n_k>0$ and stream
\begin{equation}
r_{k+1}^u=\widetilde A_kr_k^u+\frac{Kn_k}{m}b_k^u,\qquad r_0^u=e_0^u.
\label{eq:sparse}
\end{equation}
Deployment fixes probe positions across alternatives (steps $1,4,7$ for $K=8,m=3$, indexed from zero). For analysis, we draw $m$ step indices independently and uniformly with replacement. Conditional on fixed pools and reference dynamics, $\mathbb E[Kn_k/m]=1$ gives $\mathbb E[r_K^u]=\widetilde e_K^u$ for this randomized schedule (Appendix~\ref{app:moved_sampling}). The fixed schedule has no such guarantee.

\subsection{Scoring and Commitment}
\label{sec:reward_score}

We use both held-out splits in full, with $N=|\mathcal C|$ scoring prompts and $N_g=|\mathcal C_g|$ disjoint confirmation prompts. The default endpoint produces $J$ draws per scoring prompt as specified by the evaluation protocol. Let $R_{ij}=R(x_i,y_{ij})\in[0,1]$ and let $b_{ij}$ average the other rewards for $x_i$ (zero for $J=1$). Define
\begin{align}
V(\theta)&=\mathbb E_{x\sim\mathcal C,\,y\sim p_\theta^{\rm ev}}R(x,y), \label{eq:reward_utility}\\
\widehat q&=\frac1{NJ}\sum_{i=1}^N\sum_{j=1}^J
(R_{ij}-b_{ij})\tilde s_{\theta_K^0}^{\rm ev}(x_i,y_{ij}), \label{eq:reward_gradient}
\end{align}
where $\tilde s_\theta^{\rm ev}(x,y)=\nabla_\theta\log p_\theta^{\rm ev}(y\mid x)/\max\{1,|y|\}$. We extend $\widehat q$ by zeros on optimizer coordinates and score every alternative from the same batch as $\overline\Delta_u=\widehat q^\top r_K^u$. Appendix~\ref{app:metric} derives the unbiased estimator without length normalization.

In Algorithm~\ref{alg:prelude}, $\operatorname{Build}$ constructs each candidate and generates its verified material. We nominate the highest-scoring alternative only if its score is positive, breaking ties deterministically. Otherwise, we retain the default without additional training or confirmation. The nominee continues on its own material and replaces the default only if its mean paired reward gain on $\mathcal C_g$ exceeds $\tau_g$ (Appendix~\ref{app:online_algorithm}).

\setlength{\textfloatsep}{10pt}
\begin{algorithm2e}[t]
\caption{PRELUDE Update Selection}
\label{alg:prelude}
\footnotesize
\SetAlgoNoEnd
\KwIn{Checkpoint $z$, rules $\mathcal U$, splits $\mathcal C,\mathcal C_g$.}
\SetKwInput{Controls}{Controls}
\Controls{Probe budget $m$, confirmation threshold $\tau_g$.}
$(z_0^u,D^u)\gets\operatorname{Build}(z,u)$ for all $u\in\mathcal U$\;
$n\gets\operatorname{ProbeCounts}(K,m),\quad r^u\gets z_0^u-z_0^0$\;
\For{$k=0,\ldots,K-1$}{
    $(z_{k+1}^0,\widetilde A_k)\gets\operatorname{ReferenceStep}(z_k^0,D^0)$\;
    \ForEach{$u\neq u_0$}{
        $r^u\gets\widetilde A_k r^u$\;
        \lIf{$n_k>0$}{$r^u\gets r^u+\frac{Kn_k}{m}b_k^u$}
    }
}
$\widehat q\gets\operatorname{RewardGradient}(z_K^0,\mathcal C)$\;
$\widehat u\gets\arg\max_{u\neq u_0}\widehat q^\top r^u$\;
\lIf{$\widehat q^\top r^{\widehat u}\leq0$}{\Return $z_K^0$}
$\widehat z\gets\operatorname{Continue}(z_0^{\widehat u},D^{\widehat u};K)$\;
\lIf{$\operatorname{PairedGain}(\widehat z,z_K^0,\mathcal C_g)>\tau_g$}{\Return $\widehat z$}
\Return $z_K^0$\;
\end{algorithm2e}

\section{Reliable Selection with Material Feedback}
\label{sec:theory}

We analyze randomized probes and unnormalized terminal scores. Let $q=\nabla V(z_K^0)$, $\widetilde\Delta_u=q^\top\widetilde e_K^u$ and $\Delta_u=V(z_K^u)-V(z_K^0)$, with $V(z)=V(\theta)$. For certification, a positive lower bound $\overline\Delta_u-\varepsilon_u>0$ replaces the positive-score screen in Algorithm~\ref{alg:prelude}. The radii $\varepsilon_u$ are analytical error bounds. The deployed screen does not use them.

\subsection{Reliable and Efficient Selection}

Consider three nearby candidates at displacement scale $r$ in a two-correct/one-incorrect softmax learner with initial success probability of order $\lambda$ (Appendix~\ref{app:joint_selection}). Correct-answer score covariance remains $\Theta(1)$ while training curvature scales as $O(\lambda)$, yielding candidate margins $\Theta(\lambda r)$ and deterministic score error
\begin{equation}
|\Delta_u-\widetilde\Delta_u|=O(\lambda^2r+\lambda r^2). \label{eq:joint_separation}
\end{equation}
The $O(\lambda+r)$ error-to-margin ratio allows finite sampling to resolve the preferred update.

\begin{theorem}[Reliable feedback selection]
\label{thm:joint_selection}
In this family, assume unnormalized scores and exact arithmetic. There exist $\lambda_0,r_0,c_L,c_m,c_N>0$ such that for $0<\lambda<\lambda_0$, $0<r<r_0$, even $K\geq2$, and $0<\delta<1/2$, the following holds. Set $\ell=\log(12/\delta)$. If pool size $L\geq c_Lr^{-2}\ell$, probe count $m\geq c_m\ell$, and terminal sample size $N\geq c_N\lambda^{-1}\ell$, then with probability at least $1-\delta$ over pools, probes, and terminal samples, the lower-bound screen certifies and nominates the own-material optimum despite its lower immediate accuracy than the default. Shared-material continuation selects a suboptimal candidate.
\end{theorem}

With matched construction and generation costs, skipping $M-1-a$ continuations saves compute if screening costs less than $(M-1-a)Kc_T$, where $a\in\{0,1\}$ counts continued alternatives and $c_T$ is the cost per step (Appendix~\ref{app:moved_cost}).

\subsection{General Decision Certificates}

For general continuations, let $R_K$ and $E_K$ bound terminal displacement and response error under Appendix~\ref{app:moved_bounds}.

\begin{theorem}[Joint response with approximate transport]
\label{thm:response}
Under those conditions, $\|e_K-\widetilde e_K\|\leq E_K$. If $V$ has $L_V$-Lipschitz gradient on the terminal tube, then
\begin{equation}
|\Delta_u-\widetilde\Delta_u|\leq\|q\|E_K+\tfrac12L_VR_K^2. \label{eq:valuebound}
\end{equation}
\end{theorem}

Adding probe, terminal-sampling, and numerical errors yields simultaneous radii $\varepsilon_u$ (Appendix~\ref{app:moved_sampling}). Length normalization additionally requires a bias bound.

\begin{proposition}[Decision resolution]
\label{prop:selection}
On $|\overline\Delta_u-\Delta_u|\leq\varepsilon_u$ simultaneously, a positive lower endpoint certifies gain. A lower endpoint above every competing upper endpoint certifies optimality. Any returned candidate $a$ has regret at most
\begin{equation}
\max_v(\overline\Delta_v+\varepsilon_v)-(\overline\Delta_a-\varepsilon_a), \label{eq:regret}
\end{equation}
with zero default gain and radius. For a common alternative radius $\varepsilon$, the highest-scoring nominee with a positive lower endpoint (or the default if none qualifies) incurs at most $2\varepsilon$ regret.
\end{proposition}

After confirmation, Eq.~\eqref{eq:regret} applies to the returned action. The $2\varepsilon$ bound concerns the certified choice before confirmation.

\section{Experiments}
\label{sec:experiments}

We evaluate whether feedback-aware update selection improves mathematical reasoning across model families and training paradigms under matched compute budgets.

\begin{table*}[t]
\centering
\caption{Mathematical reasoning accuracy (\%). Within each backbone, horizontal rules separate Pretrained/Warm-start (gray, excluded from ranking), verified self-training, and online RLVR, with \colorbox{red!10}{\textbf{best}} and \colorbox{orange!15}{\textit{second-best}} highlighted per group. $\sum\Delta$ is computed from unrounded scores over the seven benchmarks using zero-shot MATH and GSM8K.}
\vspace{-0.1in}
\label{tab:main_results}
\footnotesize
\setlength{\tabcolsep}{4.5pt}
\renewcommand{\arraystretch}{0.9}
\resizebox{\textwidth}{!}{%
\begin{tabular}{@{}cc*{10}{r}@{}}
\toprule
\multirow{3}{*}{Model}
& \multirow{3}{*}{Method}
& \multicolumn{9}{c}{Mathematical Reasoning (\%) $\uparrow$}
& \multirow{3}{*}{$\sum\Delta$ (pp) $\uparrow$} \\
\cmidrule(lr){3-11}
& & \multicolumn{2}{c}{MATH}
& \multicolumn{2}{c}{GSM8K}
& \multirow{2}{*}{AMC23}
& \multirow{2}{*}{AIME24}
& \multirow{2}{*}{AIME25}
& \multirow{2}{*}{Olympiad}
& \multirow{2}{*}{Minerva}
& \\
\cmidrule(lr){3-4}\cmidrule(lr){5-6}
& & 0-shot & 4-shot & 0-shot & 8-shot & & & & & & \\
\midrule

\multirow{12}{*}{\rotatebox[origin=c]{90}{Qwen3-4B-Base}}
& \textcolor{gray}{Pretrained}
& \textcolor{gray}{44.58} & \textcolor{gray}{55.90} & \textcolor{gray}{15.47} & \textcolor{gray}{86.35} & \textcolor{gray}{20.08} & \textcolor{gray}{1.77} & \textcolor{gray}{0.73} & \textcolor{gray}{18.37} & \textcolor{gray}{18.75} & \textcolor{gray}{0.00} \\
& \textcolor{gray}{Warm-start}
& \textcolor{gray}{47.60} & \textcolor{gray}{50.12} & \textcolor{gray}{76.95} & \textcolor{gray}{84.23} & \textcolor{gray}{16.41} & \textcolor{gray}{1.04} & \textcolor{gray}{0.31} & \textcolor{gray}{9.78} & \textcolor{gray}{10.29} & \textcolor{gray}{+42.64} \\
\cmidrule(lr){2-12}
& Iterative RFT
& 50.46 & \resultsecond{54.06} & 79.68 & 86.58 & 25.23 & 1.88 & 0.83 & 14.07 & 14.34 & +66.75 \\
& STaR \venuetag{NeurIPS 2022}
& 48.14 & 48.90 & 78.47 & 83.93 & 24.45 & 1.25 & 0.94 & 13.78 & 16.54 & +63.83 \\
& SEAL \venuetag{NeurIPS 2025}
& 52.80 & \resultbest{54.56} & 82.49 & 86.50 & \resultsecond{28.52} & \resultsecond{2.19} & 0.73 & \resultbest{18.81} & \resultsecond{18.38} & \resultsecond{+84.17} \\
& CPM\"obius \venuetag{ICML 2026}
& 52.76 & 53.28 & \resultbest{84.08} & \resultsecond{86.81} & 26.95 & 1.46 & 0.83 & 18.37 & 15.44 & +80.15 \\
& SOAR-PS \venuetag{ICML 2026}
& \resultsecond{52.92} & 53.04 & 82.87 & 85.60 & 26.48 & 1.67 & \resultsecond{1.04} & 17.93 & 15.07 & +78.23 \\
& \textbf{PRELUDE-RFT (Ours)}
& \resultbest{55.20} & 54.04 & \resultsecond{84.00} & \resultbest{86.96} & \resultbest{32.03} & \resultbest{2.92} & \resultbest{1.46} & \resultsecond{18.67} & \resultbest{20.59} & \resultbest{+95.12} \\
\cmidrule(lr){2-12}
& GRPO \venuetag{arXiv 2024}
& 69.78 & 63.08 & 88.02 & 89.69 & \resultsecond{45.70} & 8.44 & 5.73 & 33.63 & 18.75 & +150.31 \\
& NFT \venuetag{ICLR 2026}
& \resultsecond{71.20} & \resultsecond{64.10} & 88.48 & \resultbest{89.84} & 43.05 & \resultsecond{8.75} & \resultsecond{7.50} & \resultsecond{37.48} & \resultbest{29.78} & \resultsecond{+166.49} \\
& CROPI \venuetag{ACL 2026}
& 64.16 & 60.68 & \resultbest{90.98} & 89.23 & 43.36 & 7.60 & 6.25 & 32.74 & 26.10 & +151.45 \\
& \textbf{PRELUDE-GRPO (Ours)}
& \resultbest{74.16} & \resultbest{66.52} & \resultsecond{90.67} & \resultsecond{89.76} & \resultbest{49.30} & \resultbest{11.35} & \resultbest{10.00} & \resultbest{40.15} & \resultsecond{29.41} & \resultbest{+185.30} \\
\midrule

\multirow{12}{*}{\rotatebox[origin=c]{90}{OLMo-3-7B-Base}}
& \textcolor{gray}{Pretrained}
& \textcolor{gray}{21.76} & \textcolor{gray}{41.00} & \textcolor{gray}{10.92} & \textcolor{gray}{75.66} & \textcolor{gray}{6.41} & \textcolor{gray}{0.42} & \textcolor{gray}{0.00} & \textcolor{gray}{5.63} & \textcolor{gray}{5.88} & \textcolor{gray}{0.00} \\
& \textcolor{gray}{Warm-start}
& \textcolor{gray}{37.18} & \textcolor{gray}{39.54} & \textcolor{gray}{68.23} & \textcolor{gray}{78.09} & \textcolor{gray}{12.50} & \textcolor{gray}{0.42} & \textcolor{gray}{0.21} & \textcolor{gray}{4.89} & \textcolor{gray}{8.46} & \textcolor{gray}{+80.87} \\
\cmidrule(lr){2-12}
& Iterative RFT
& 41.96 & 42.54 & 74.45 & \resultbest{83.55} & 18.52 & 0.21 & 0.10 & 10.96 & 8.82 & +104.02 \\
& STaR \venuetag{NeurIPS 2022}
& 38.38 & 43.28 & \resultsecond{75.59} & 82.11 & 14.77 & 0.21 & 0.42 & 10.07 & 12.87 & +101.29 \\
& SEAL \venuetag{NeurIPS 2025}
& 42.52 & \resultbest{43.82} & 75.51 & 81.43 & 20.39 & \resultsecond{1.04} & 0.21 & 14.07 & 12.50 & \resultsecond{+115.23} \\
& CPM\"obius \venuetag{ICML 2026}
& \resultsecond{42.62} & 43.18 & 70.58 & 82.79 & \resultsecond{22.11} & 0.52 & \resultsecond{0.62} & \resultbest{14.52} & \resultbest{14.34} & +114.30 \\
& SOAR-PS \venuetag{ICML 2026}
& 42.40 & \resultsecond{43.52} & 71.95 & \resultsecond{83.09} & 20.47 & \resultsecond{1.04} & 0.31 & \resultsecond{14.22} & \resultsecond{13.97} & +113.35 \\
& \textbf{PRELUDE-RFT (Ours)}
& \resultbest{45.34} & 42.88 & \resultbest{79.38} & 83.02 & \resultbest{22.66} & \resultbest{1.98} & \resultbest{0.94} & \resultsecond{14.22} & 12.50 & \resultbest{+126.00} \\
\cmidrule(lr){2-12}
& GRPO \venuetag{arXiv 2024}
& 51.12 & \resultsecond{61.74} & 84.38 & \resultbest{87.87} & \resultsecond{45.86} & 10.62 & \resultsecond{10.21} & \resultsecond{35.70} & 19.85 & +206.74 \\
& NFT \venuetag{ICLR 2026}
& \resultsecond{62.38} & 60.66 & 84.46 & 86.28 & 44.14 & \resultsecond{12.50} & \resultsecond{10.21} & \resultsecond{35.70} & 23.53 & \resultsecond{+221.92} \\
& CROPI \venuetag{ACL 2026}
& 60.40 & 57.06 & \resultbest{88.93} & 86.20 & 40.16 & 7.60 & 8.85 & 31.26 & \resultbest{27.21} & +213.39 \\
& \textbf{PRELUDE-GRPO (Ours)}
& \resultbest{68.66} & \resultbest{62.24} & \resultsecond{84.76} & \resultsecond{87.49} & \resultbest{46.33} & \resultbest{13.33} & \resultbest{11.77} & \resultbest{37.33} & \resultsecond{26.84} & \resultbest{+238.02} \\

\bottomrule
\end{tabular}%
}
\vspace{-0.1in}
\end{table*}

\subsection{Experimental Setup}
\label{sec:experimental_setup}
\label{sec:evaluation_protocol}

\textbf{Models and baselines.} We evaluate Qwen3-4B-Base~\citep{qwen3_2025} and OLMo-3-7B-Base~\citep{olmo3_2025}. Methods share a rank-16 LoRA warm start within each backbone. Verified self-training baselines include Iterative RFT, STaR~\citep{zelikman2022star}, SEAL-Math~\citep{zweiger2025seal}, CPM\"obius~\citep{cpmobius2026}, and SOAR-PS~\citep{soar2026}. Online RLVR baselines include GRPO~\citep{shao2024deepseekmath}, NFT~\citep{chen2026nft}, and CROPI~\citep{zhu2026cropi}.

\textbf{Data and metrics.} We split MATH~\citep{hendrycks2021math} training problems into disjoint warm-start, generation, scoring ($N=256$), confirmation ($N_g=122$), and development sets. We evaluate on MATH, GSM8K~\citep{cobbe2021gsm8k}, AMC23, AIME24, AIME25, OlympiadBench~\citep{he2024olympiadbench}, and Minerva Math~\citep{lewkowycz2022solving} with a 4{,}096-token limit and no majority voting. MATH (0/4-shot) and GSM8K (0/8-shot) use greedy decoding; the remaining five benchmarks use zero-shot sampling at temperature $0.7$ with 32 draws per question on AMC23, AIME24, and AIME25, and one draw on OlympiadBench and Minerva Math. We report unweighted mean accuracy (Avg.) and the sum of signed accuracy gains over pretraining ($\sum\Delta$, in percentage points), both computed from unrounded scores using zero-shot MATH and GSM8K.

\textbf{Training and selection.} \method-RFT performs five self-training rounds, each using $1{,}536$ prompts, $b=4$ construction steps, $K=8$ continuation steps, and $m=3$ probes. The four rules are the default, a verification cue, medium-difficulty upweighting, and a higher learning rate. At RLVR steps $64$ and $144$, two paired probes ($m=2$) of $256$ responses each compare the default, a boundary-difficulty curriculum, and a shorter rollout cap; the confirmed regime persists between decisions.

\textbf{Evaluation protocol and compute budgets.} We compare all methods under matched training compute budgets within each backbone and paradigm (e.g., $4.20$ GPU-h for RFT and $15.40$ GPU-h for online RLVR on Qwen3-4B-Base). Each method receives the same GPU-hour ceiling covering generation, verification, optimization, and selection overhead. Baselines may execute additional updates within this ceiling, while \method{} accounts for candidate construction, probing, scoring, and confirmation within the same allowance (Appendix~\ref{app:moved_cost}). \method{} uses length-normalized LOO4 scoring ($J=4$ draws per prompt) and sends only the highest-scoring alternative with $\overline{\Delta}_u\geq0$ to independent paired confirmation ($\tau_g=1.0$\,pp for RFT; $0.5$\,pp for RLVR).

\subsection{Main Results}
\label{sec:main_results}

\circnum{1} \textbf{\method-RFT leads verified self-training on Qwen.}
On Qwen3-4B-Base, \method-RFT reaches $55.20\%$ MATH 0-shot accuracy and $+95.12$\,pp in $\sum\Delta$, ranking first among verified self-training methods (Table~\ref{tab:main_results}). It outperforms Iterative RFT by $28.37$\,pp in $\sum\Delta$ and SEAL, the strongest competing baseline, by $10.95$\,pp. Gains over SEAL hold on six of the seven benchmarks, including $+3.51$\,pp on AMC23 and $+2.40$\,pp on MATH 0-shot. Under matched compute budgets, allocating compute to feedback-aware update selection yields larger gains than spending the same allowance on additional default self-training.

\circnum{2} \textbf{\method-GRPO improves reasoning across benchmarks.}
Extending paired-probe selection and confirmation to persistent online RLVR blocks, \method-GRPO on Qwen3-4B-Base reaches $74.16\%$ MATH 0-shot accuracy and $+185.30$\,pp in $\sum\Delta$, exceeding GRPO by $34.99$\,pp and NFT by $18.81$\,pp. Relative to GRPO, \method-GRPO improves on all seven benchmarks, including $+6.52$\,pp on OlympiadBench and $+10.66$\,pp on Minerva Math, while completing slightly fewer optimizer updates ($256$ vs.\ $260$).

\circnum{3} \textbf{The benefits of \method\ transfer across model families.}
On OLMo-3-7B-Base, \method-RFT reaches $+126.00$\,pp in $\sum\Delta$, outperforming Iterative RFT by $21.98$\,pp and SEAL by $10.77$\,pp. In online RLVR, \method-GRPO achieves $+238.02$\,pp in $\sum\Delta$, surpassing GRPO by $31.28$\,pp and NFT by $16.10$\,pp. These results indicate that feedback-aware update selection generalizes across both model families and training paradigms.

\section{Conclusion}
Recursive self-improvement couples each model update to the supervision it creates for subsequent learning. Our analysis identifies its response mechanism and proves that even entirely correct material can reverse a first-order candidate preference. \method\ estimates learner and material effects along one reference continuation and values them through a shared task-reward gradient. Explicit error margins and compute accounting determine when this estimate supports reliable selection with fewer full continuations. The resulting decision principle is to select updates for the next learning cycle they create.


\bibliographystyle{icml2027}
\bibliography{references}

\clearpage
\appendix
\onecolumn

\section{Formulation and Evaluation Utilities}
\label{app:moved_details}

\subsection{Training Objective and Dynamics}
\label{app:moved_formulation}
Each rule $u\in\mathcal U$ specifies a sampling distribution $Q_u(D,H)$, an optional input transformation $\tau_u$ applied with probability $\gamma_u$, and optimizer offsets $(a_u,c_u)$ (unused fields take default values). During the $b$ construction steps, $\eta_j^u=\eta_j^0e^{a_u}$, $\beta_u=\beta_0e^{c_u}$, and
\begin{equation}
\mathcal L_{\rm build}(\theta;D,H,u)=\mathbb E_{(x,y)\sim Q_u}\ell_{\rm SFT}(\theta;\tau_u(x;\xi_u(x)),y)+\beta_u\mathbb E_{x\sim A}\KL(p_{\rm ref}(\cdot|x)\Vert p_\theta(\cdot|x)),
\label{eq:construction_loss}
\end{equation}
where $\xi_u(x)\sim\mathrm{Bernoulli}(\gamma_u)$ is drawn once per prompt before construction ($\tau_u(x;0)=x$, and $\tau_u$ also defaults to $x$ if adding the cue would exceed the sequence cap). Every target $y$ is an unchanged student-generated, verifier-accepted solution from $D$; the anchor set $A$ and reference policy $p_{\rm ref}$ are shared. Optimizer-only rules vary $(a_u,c_u)$ alone, whereas sampling and input-conditioning rules set $a_u=c_u=0$.

After construction, all candidates share the default schedule, matched token budgets, and continuation objective
\begin{equation}
\mathcal L_0(\theta;D^u)=\mathcal L_{\rm SFT}(\theta;D^u)+\beta_0\mathbb{E}_{x\sim A}\KL(p_{\rm ref}(\cdot|x)\Vert p_\theta(\cdot|x)), \label{eq:loss}
\end{equation}
yielding the reference trajectory $z_{k+1}^0=\Phi_k(z_k^0;D^0)$ ($0\leq k<K$):
\begin{equation}
z_{k+1}^0=\Phi_k(z_k^0;D^0),\qquad 0\leq k<K. \label{eq:refpath}
\end{equation}
Conditioned on realized pools and continuation randomness, define
\begin{equation}
e_0^u=z_0^u-z_0^0,\qquad A_k=\partial_z\Phi_k(z_k^0;D^0),\qquad b_k^u=\Phi_k(z_k^0;D^u)-\Phi_k(z_k^0;D^0). \label{eq:forcing}
\end{equation}
The ideal local response is $\widehat e_{k+1}^u=A_k\widehat e_k^u+b_k^u$ ($\widehat e_0^u=e_0^u$), with terminal score $q^\top\widehat e_K^u$. Factoring the optimizer step as
\begin{equation}
\Phi_k(z;D)=\Psi_k(z,g_k(\theta;D)),\qquad g_k(\theta;D)=\nabla_\theta\mathcal L_{0,k}(\theta;D), \label{eq:optimizer}
\end{equation}
the implemented transport $\widetilde A_k=\partial_z\Psi_k(z_k^0,g_k^0)$ detaches the reference gradient (Adam form in Appendix~\ref{app:optimizer}).

\subsection{Reward Evaluation and Commitment}
\label{app:metric}
Control prompts are drawn uniformly from a fixed held-out set. Equation~\eqref{eq:reward_utility} uses binary verifier reward (zero for truncated or invalid outputs) at temperature $0.7$ with full-support sampling, a common response cap, and disabled dropout; locked test benchmarks separately evaluate greedy accuracy and validity.

In Eq.~\eqref{eq:reward_gradient}, the $N$ prompt groups are independent of the pools and probe indices, with $J$ conditionally independent draws per prompt ($J=4$ for LOO4). Let $s_{ij}=\nabla_\theta\log p_\theta^{\rm ev}(y_{ij}\mid x_i)$ at $\theta_K^0$. Since $b_{ij}$ excludes $y_{ij}$, $\mathbb E[b_{ij}s_{ij}\mid x_i]=0$. Thus the unnormalized estimator $(NJ)^{-1}\sum_{i,j}(R_{ij}-b_{ij})s_{ij}$ is unbiased for $q$ on the parameter coordinates. Deployment uses $s_{ij}/|y_{ij}|$ to limit the influence of long responses. This can introduce bias because length depends on the sampled response. Microbatch accumulation skips groups with $J>1$ and identical rewards, for which all advantages vanish.

After real continuation, the nominee and saved default are evaluated on a shared fresh batch of $N_g$ prompts and committed iff $\widehat V_u-\widehat V_0>\tau_g$ (with $\tau_g$ calibrated on development parents and frozen; analytically, $\tau_g=\sqrt{2\log(2/\delta_g)/N_g}$ gives confidence $1-\delta_g$ via Hoeffding's inequality). The reference-solution control replaces only the terminal gradient at matched cost via $V_{\rm ref}(\theta)=\frac1{n_c}\sum_i\exp[\frac1{\ell_i}\sum_{j=1}^{\ell_i}\log p_\theta(y_{ij}\mid x_i,y_{i,<j})]$.

\section{Proofs and Estimator Details}
\label{app:proofs}

\subsection{Verified-Material Response and Ranking Reversal}
\label{app:verified}
\label{app:verified_reversal}
Fix a prompt and parameter-independent accepted set $\mathcal Y_+$. Assume smooth positive probabilities, $Q(\theta)=\sum_{y\in\mathcal Y_+}p_\theta(y)>0$, valid derivative-expectation interchange, and a shared policy for generation and population SFT.

\begin{proposition}[Verified-material response]
\label{prop:verified_response}
For $\Phi(\theta;P)=\theta+\eta\mathbb{E}_Ps_\theta$, the Jacobians at $\theta_0$ of $\Phi(\theta;P_\theta^+)$ and $\Phi(\theta;P_{\theta_0}^+)$ are
\begin{equation}
J_{\rm own}=A+\eta C,\qquad J_{\rm shared}=A, \label{eq:verified_covariance}
\end{equation}
where $A=I+\eta\mathbb{E}_{P_{\theta_0}^+}\nabla s_{\theta_0}$ and $C=\operatorname{Cov}_{P_{\theta_0}^+}(s_{\theta_0})$.
\end{proposition}
Here $A$ propagates learner shifts under fixed material, while $\eta C$—with $C$ the conditional Fisher information \citep{louis1982observed}—captures shifting correct-answer frequencies. For displacement $h$ and terminal utility gradient $q$, the extra material response is $\eta q^\top Ch+O(\|h\|^2)$, which vanishes at first order iff $q^\top Ch=0$ and satisfies $|q^\top Ch|\leq\sqrt{\operatorname{Var}(q^\top s)\operatorname{Var}(h^\top s)}$.

\begin{proof}[Proof of Proposition~\ref{prop:verified_response}]
With $s_\theta=\nabla\log p_\theta$, direct differentiation gives $g(\theta):=\mathbb{E}_{P_\theta^+}s_\theta=\nabla\log Q(\theta)$ and $\nabla\log P_\theta^+(y)=s_\theta(y)-g(\theta)$, whence $Dg(\theta)=\mathbb{E}_{P_\theta^+}\nabla s_\theta+\operatorname{Cov}_{P_\theta^+}(s_\theta)$. Thus $T_{\rm own}(\theta)=\theta+\eta g(\theta)$ and $T_{\rm sh}(\theta)=\theta+\eta\mathbb{E}_{P_{\theta_0}^+}s_\theta$ coincide at $\theta_0$ with Jacobians $A+\eta C$ and $A$. Composing with a smooth utility and Taylor expanding yields the value response.
\end{proof}

\begin{proof}[Proof of Proposition~\ref{prop:fixed_pool_feedback}]
Write $U(D)=U_K(z_0^0,D)$ and $S(D)=S_{\phi_0}(D)$. Differentiating $F^{\rm rec}(u)=\mathbb E_{D\sim\mathcal P_{\phi(u)}}[U_K(z_0(u),D)]$ and $F^{\rm sh}(u)=\mathbb E_{D\sim\mathcal P_{\phi_0}}[U_K(z_0(u),D)]$ at $u_0$ yields $\nabla_u(F^{\rm rec}-F^{\rm sh})|_{u_0}=J_\phi^\top\mathbb E_{\mathcal P_{\phi_0}}[U(D)S(D)]$. Since $\mathbb E_{\mathcal P_{\phi_0}}[S(D)]=0$, this equals $J_\phi^\top\operatorname{Cov}_{\mathcal P_{\phi_0}}(S(D),U(D))$, proving Eq.~\eqref{eq:fixed_pool_feedback}. When $\mathcal P_{\phi_0}$ factorizes across prompts, $S(D)=\sum_i s_{\phi_0}^i(d_i)$ with $\mathbb E[s_{\phi_0}^i(d_i)]=0$, giving the prompt-wise decomposition
\begin{equation}
\operatorname{Cov}_{\mathcal P_{\phi_0}}(S_{\phi_0}(D),U_K)=\sum_{i=1}^n\operatorname{Cov}_{d_i\sim\mathcal P_{\phi_0}^i}(s_{\phi_0}^i(d_i),\tau_i(d_i)).
\label{eq:prompt_feedback}
\end{equation}
Since $F^{\rm rec}(u_0)=F^{\rm sh}(u_0)$, locally bounded Hessians yield the $O(\|h\|^2)$ remainder.
\end{proof}

\begin{proof}[Proof of Proposition~\ref{prop:verified_reversal}]
Consider one prompt with responses $a,b,c$, where $a,b$ are correct, logits $(w+v,w-v,0)$ for $\theta=(w,v)$, success probability $Q=p_a+p_b$, and features $f_a=(1,1)$, $f_b=(1,-1)$, $f_c=(0,0)$. At $\theta_0=(-\log(2)/2,\log(2)/2)$, $(p_a,p_b,p_c)=(2/5,1/5,2/5)$ and $P_0^+=(2/3,1/3)$. One population SFT step with $\eta=1/2$ is $\Phi(\theta;P)=\theta+\tfrac12(\mathbb{E}_P f-\mathbb{E}_{p_\theta}f)$, giving at $\theta_0$:
\[
A=\begin{pmatrix}22/25&-1/25\\-1/25&18/25\end{pmatrix},\qquad C=\begin{pmatrix}0&0\\0&8/9\end{pmatrix},
\]
with common endpoint $\theta_1=\theta_0+(1/5,1/15)$. For $q=\nabla Q(\theta_1)$, $q_w>0$ and $\gamma:=q_v/q_w=(2e^{2/15}-1)/(2e^{2/15}+1)\in(1/3,17/43)$ since $1<e^{2/15}<15/13$.

To keep success fixed, write $v_0=(\log 2)/2$, $w_0=-v_0$, and take
\[
v(t)=v_0-t,\qquad w(t)=w_0+\log\frac{\cosh v_0}{\cosh(v_0-t)}.
\]
Then $2e^{w(t)}\cosh v(t)=3/2$, so $Q(\theta(t))=3/5$ for every $t$, while the odds $p_a/p_b=e^{2v(t)}$ change. The tangent is $h=\theta'(0)=(1/3,-1)^\top$. By Proposition~\ref{prop:verified_response}, the terminal success derivatives are
\[
d_{\rm sh}=q^\top Ah=q_w\left(\frac13-\frac{11}{15}\gamma\right)>0,\qquad
d_{\rm own}=q^\top(A+\tfrac12 C)h=q_w\left(\frac13-\frac{53}{45}\gamma\right)<0.
\]
The stated bounds on $\gamma$ give both signs. Hence $\theta(t)$ and $\theta(-t)$ have opposite rankings for all sufficiently small $t>0$.
\end{proof}

\subsection{Local Feedback Response and Selection Loss}
\label{app:ranking}
For continuous post-intervention coordinates $u$ with state $z(u)$, material distribution $p_u(D)$, and expected terminal utility $\psi(z,D)$, define $F^{\rm rec}(u)=\mathbb{E}_{p_u}\psi(z(u),D)$, $F^{\rm sh}(u)=\mathbb{E}_{p_{u_0}}\psi(z(u),D)$, and $B(u)=F^{\rm rec}(u)-F^{\rm sh}(u)$.

\begin{proposition}[Local feedback response]
\label{prop:local}
Under common support, differentiability, and valid interchange of expectation and differentiation,
\begin{equation}
\nabla F^{\rm rec}(u_0)=\nabla F^{\rm sh}(u_0)+g_{\rm fb},\qquad g_{\rm fb}=\mathbb{E}_{p_{u_0}}[\psi(z(u_0),D)\nabla_u\log p_u(D)|_{u_0}].
\end{equation}
With locally bounded Hessians, $B(u_0+h)=g_{\rm fb}^\top h+O(\|h\|^2)$.
\end{proposition}
\begin{proof}[Proof of Proposition~\ref{prop:local}]
Differentiating $F^{\rm rec}(u)=\int\psi(z(u),D)p_u(D)\,dD$ gives $\nabla_uF^{\rm rec}(u)=J_z(u)^\top\mathbb{E}_{p_u}\nabla_z\psi(z(u),D)+\mathbb{E}_{p_u}[\psi(z(u),D)\nabla_u\log p_u(D)]$. Evaluating at $u_0$ (where $B(u_0)=0$) and Taylor expanding proves the claim. For discrete rules and top-$p$ decoding, our online estimator conditions on realized pools via finite-difference probes $b_k^u$ without differentiating through generation or verification.
\end{proof}

For maximizers $u_{\rm rec}^*,u_{\rm sh}^*$ under a fixed tie rule, the selection loss from holding material fixed is
\begin{equation}
\mathcal R_{\rm fb}=F^{\rm rec}(u_{\rm rec}^*)-F^{\rm rec}(u_{\rm sh}^*). \label{eq:feedback}
\end{equation}
With $\omega=\max_u B(u)-\min_u B(u)$, shared-material optimality gives $\mathcal R_{\rm fb}\leq\omega$ (or $\omega+2e$ under uniform score error $e$). Since $F^{\rm rec}(u)-F^{\rm rec}(u_{\rm sh}^*)=B(u)-B(u_{\rm sh}^*)-[F^{\rm sh}(u_{\rm sh}^*)-F^{\rm sh}(u)]$, feedback reverses preference whenever its material advantage exceeds the shared-material deficit.

\textbf{Why first-order feedback can coexist with a small interaction.}
Let $W(z,\phi)=\mathbb E_{D\sim\mathcal P_\phi}U_K(z,D)$, $\delta z=z_0^u-z_0^0$, and $\delta\phi=\phi(u)-\phi_0$. Conditional on the constructed candidates, the expected interaction is the mixed difference of $W$ between the two learners and generators. If $W$ is twice continuously differentiable on a neighborhood of the intervening rectangle and $\|\partial_z\partial_\phi W\|\leq C$, integrating along both segments gives
\[
\mathbb E G_u^{\rm int}
=\int_0^1\!\!\int_0^1
\delta z^\top\partial_z\partial_\phi W(z_0^0+s\delta z,\phi_0+t\delta\phi)\delta\phi\,dt\,ds,
\qquad
|\mathbb E G_u^{\rm int}|\leq C\|\delta z\|\,\|\delta\phi\|.
\]
For two $O(r)$ shifts this expectation is $O(r^2)$, even when $B(u)$ has a nonzero first-order term. This bound concerns the population interaction. Appendix~\ref{app:moved_bounds} treats realized pools and transport error separately.

\subsection{Propagated Response Error}
\label{app:moved_bounds}
Fix candidate $u$, realized pools, and continuation randomness under Euclidean norms (dual norm $\|\cdot\|_*$). On convex tubes containing the compared paths, assume $\Phi_k(\cdot;D^u)$ has $L_k$-Lipschitz derivative and
\begin{equation}
\|\partial_z\Phi_k(z_k^0;D^u)-A_k\|\leq\kappa_k. \label{eq:constants}
\end{equation}
With $a_k=\|A_k\|$, $R_0^u=\|e_0^u\|$, and directional transport bound $\xi_k^u=\|(A_k-\widetilde A_k)\widetilde e_k^u\|\leq\bar\xi_k^u$, define
\begin{align}
R_{k+1}^u&=(a_k+\kappa_k)R_k^u+\|b_k^u\|+\tfrac12L_k(R_k^u)^2, \label{eq:tube}\\
\xi_k^u&=\|(A_k-\widetilde A_k)\widetilde e_k^u\|\leq\bar\xi_k^u, \label{eq:directional_error}\\
E_{k+1}^u&=a_kE_k^u+\bar\xi_k^u+\kappa_kR_k^u+\tfrac12L_k(R_k^u)^2, \label{eq:error_recursion}
\end{align}
with $E_0^u=0$ (keeping associated balls inside the tubes). Unrolling yields the bound in Theorem~\ref{thm:response}:
\begin{equation}
E_K^u=\sum\nolimits_{k=0}^{K-1}P_{k+1,K}\left(\bar\xi_k^u+\kappa_kR_k^u+\tfrac12L_k(R_k^u)^2\right),\qquad P_{k+1,K}=\prod_{j=k+1}^{K-1}a_j. \label{eq:statebound}
\end{equation}

\begin{proof}[Proof of Theorem~\ref{thm:response}]
Let $e_k^u=z_k^u-z_k^0$ and $d_k^u=e_k^u-\widetilde e_k^u$. Taylor expansion gives $e_{k+1}^u=A_ke_k^u+b_k^u+\rho_k^u$ with $\|\rho_k^u\|\leq\kappa_k\|e_k^u\|+\tfrac12L_k\|e_k^u\|^2$, so $\|e_k^u\|\leq R_k^u$ by induction. Subtracting the approximate recurrence gives $d_{k+1}^u=A_kd_k^u+(A_k-\widetilde A_k)\widetilde e_k^u+\rho_k^u$, whence $\|d_{k+1}^u\|\leq a_k\|d_k^u\|+\bar\xi_k^u+\kappa_kR_k^u+\tfrac12L_k(R_k^u)^2$; unrolling proves Eq.~\eqref{eq:statebound}. Taylor expanding $V$ gives $V(z_K^u)-V(z_K^0)=q^\top e_K^u+\zeta$ ($|\zeta|\leq\tfrac12L_V(R_K^u)^2$), and Cauchy--Schwarz yields Eq.~\eqref{eq:valuebound}.
\end{proof}

By the chain rule, the omitted directional term is
\begin{equation}
(A_k-\widetilde A_k)\widetilde e_k^u=\partial_g\Psi_k(z_k^0,g_k^0)\left[\nabla_\theta^2\mathcal L_{0,k}(\theta_k^0;D^0)\widetilde e_{\theta,k}^u\right]. \label{eq:dropped}
\end{equation}
For fixed $K$ and local perturbations $\|e_0^u\|,\|b_k^u\|,\kappa_k=O(r)$, nonlinear and state--material remainders are $O(r^2)$; whenever $\bar\xi_k^u=o(r)$ (e.g., $O(\lambda r)$ in Theorem~\ref{thm:joint_selection}), deterministic score error is asymptotically negligible relative to $\Theta(r)$ margins.

\subsection{Resolvable Verified Feedback}
\label{app:nonvacuous}
\label{app:joint_selection}
We prove Theorem~\ref{thm:joint_selection} and its cost condition Eq.~\eqref{eq:joint_savings} under exact arithmetic and fixed post-generation pools.

\textbf{Construction and population rankings.}
Let $\theta=(w,v)$ have logits $(w+v,w-v,0)$ for answers $a,b,c$ ($a,b$ correct) with features $f_a=(1,1)^\top$, $f_b=(1,-1)^\top$, $f_c=0$, so $Q(\theta)=\frac{2e^w\cosh v}{1+2e^w\cosh v}$, $d(v)=\tanh v$, and $\mu(\theta)=Q(\theta)(1,d(v))^\top$. A verified pool with empirical mean $(1,\widehat d)^\top$ gives full-batch SGD $\Phi_k(\theta;\widehat d)=\theta+\eta_k[(1,\widehat d)^\top-\mu(\theta)]$. Fix $v_*>0$, $T>0$, $\nu\in(0,1)$, and for even $K\geq2$ set $\eta_k=T[1+\nu(-1)^k]/K$. Define $d_*=\tanh v_*$, $c_*=1-d_*^2$, $\bar v=v_*+Td_*$, $\bar d=\tanh\bar v$, $h=(\bar d(1+Tc_*/2),-1)^\top$, default $\theta_0=(\log\lambda,v_*)$, and candidates $\theta_0^s=\theta_0+sh$ ($s\in\{-r,0,r\}$). In coordinates $(w-\log\lambda,v)$, derivatives of $\mu$ are $O(\lambda)$ and $\sum_k\eta_k=T$, so terminal success probabilities divided by $\lambda$ converge uniformly in $K$ to $F_{\rm sh}(s)=2e^{T+sh_w}\cosh(v_*-s+Td_*)$ and $F_{\rm own}(s)=2e^{T+sh_w}\cosh(v_*-s+T\tanh(v_*-s))$. Thus, with $\kappa=e^T\cosh(\bar v)\bar dTc_*>0$,
\begin{equation}
\Delta_{\rm sh}(s)=\kappa\lambda s+O(\lambda s^2+\lambda^2|s|),\qquad \Delta_{\rm own}(s)=-\kappa\lambda s+O(\lambda s^2+\lambda^2|s|), \label{eq:joint_reversal}
\end{equation}
while immediate gain has positive slope $2\cosh(v_*)[h_w-d_*]$. Hence shared continuation and immediate accuracy favor $+r$, whereas own continuation favors $-r$ for small $\lambda,r$.

\textbf{Finite pools, transport, and sampling.}
Drawing $L$ IID accepted answers per candidate with empirical sign mean $\widehat d_s$, Hoeffding's inequality and a union bound give $\Pr(\max_s|\widehat d_s-d_s|>\xi r)\leq6\exp(-L\xi^2r^2/2)$. Choosing $\xi,\lambda,r$ small and budgets
\begin{equation}
L\geq c_Lr^{-2}\ell,\qquad m\geq c_m\ell,\qquad N\geq c_N\lambda^{-1}\ell,\qquad \ell=\log(12/\delta), \label{eq:joint_budgets}
\end{equation}
with $\delta_p=\delta_m=\delta_N=\delta/3$, ensures own-material gains of $-r$ and $+r$ are $\geq\kappa\lambda r/2$ and $\leq-\kappa\lambda r/2$ (and shared-material gains have opposite signs) with probability $\geq 1-\delta_p$.

Since $H=D\mu=\operatorname{Cov}_{p_\theta}(f)$ obeys $\|H\|\leq 2Q$, frozen-gradient SGD has $\widetilde A_k=I$, $b_k^s=\eta_k(0,\delta d_s)^\top$ ($\delta d_s=\widehat d_s-\widehat d_0$), and $\widetilde e_K^s=sh+T(0,\delta d_s)^\top$. Along all paths, $Q\leq Q_{\max}:=\min\{1,2\lambda e^{r|h_w|+T}\cosh(v_*+r+2T)\}$. For small $\lambda,r$, $2\eta_{\max}Q_{\max}\leq 1$ makes integrated Jacobians nonexpansive, so with $R_s=\|sh\|+T|\delta d_s|$, $\|e_k^s\|\leq R_s$ and $\|e_K^s-\widetilde e_K^s\|\leq 2TQ_{\max}R_s$. Using $\|\nabla Q\|\leq\sqrt2Q_{\max}$ and $\|D^2Q\|\leq2Q_{\max}$, Taylor expansion yields
\begin{equation}
|\Delta_s-\widetilde\Delta_s|\leq D_s:=2\sqrt2TQ_{\max}^2R_s+Q_{\max}R_s^2, \label{eq:joint_deterministic}
\end{equation}
which is $O(\lambda^2 r+\lambda r^2)$, proving Eq.~\eqref{eq:joint_separation}.

For shared IID probe indices, $\widehat T=(K/m)\sum_{j=1}^m\eta_{I_j}$ satisfies $|\widehat T-T|\leq t_m:=T\nu\sqrt{2\log(2/\delta_m)/m}$ with probability $\geq 1-\delta_m$, contributing at most $Q_{\max}|\delta d_s|t_m$ to score error. At the reference endpoint, reward-gradient samples $X=R(y)[f_y-\mu(\theta_K^0)]$ have coordinate variance $\leq 4Q_{\max}$ and bound $4$, so Bernstein's inequality gives $\|\widehat q-q\|\leq\sqrt2 B_N$ with $B_N=\sqrt{8Q_{\max}\ell_N/N}+8\ell_N/(3N)$ ($\ell_N=\log(4/\delta_N)$) with probability $\geq 1-\delta_N$. With $R'_s=\|sh\|+T(1+\nu)|\delta d_s|$, simultaneous radii
\begin{equation}
\varepsilon_s=D_s+Q_{\max}|\delta d_s|t_m+\sqrt2R'_sB_N \label{eq:joint_radius}
\end{equation}
obey $\varepsilon_s/(\lambda r)\leq C[\lambda+r+\sqrt{\ell/m}+\sqrt{\ell/(N\lambda)}+\ell/(N\lambda)]$. Choosing small $\lambda_0,r_0$ and large constants in Eq.~\eqref{eq:joint_budgets} gives $\varepsilon_s<\kappa\lambda r/4$, certifying $-r$ as optimal and proving Theorem~\ref{thm:joint_selection}.

\textbf{Cost and commitment.}
Let $C_{\rm common}$ cover matched construction and pool generation. With at most one alternative continued, $C_{\rm PRELUDE}\leq C_{\rm common}+2Kc_T+2Kc_v+C_{\rm fixed}$ while $C_{\rm exhaustive}\geq C_{\rm common}+3Kc_T$, where $C_{\rm fixed}$ (probes, scoring, confirmation, transfers) is independent of $K$. Thus PRELUDE beats exhaustive three-candidate continuation whenever
\begin{equation}
K(c_T-2c_v)>C_{\rm fixed}. \label{eq:joint_savings}
\end{equation}
Final commitment resolves a proportional-margin threshold with $N_g=O((\lambda r^2)^{-1}\log(1/\delta_g))$ fresh samples by Bernstein's inequality. Raw generation takes $\Theta(L/\lambda)$ attempts in expectation; generation cancels only against the matched exhaustive comparator and remains charged against default RSI.

\subsection{Streaming Estimation, Sampling, and Decision Guarantees}
\label{app:moved_sampling}
Setting $w_K=q$ and $w_k=\widetilde A_k^\top w_{k+1}$ gives the adjoint identity (connecting to iterative machine teaching \citep{liu2017iterative} and differentiable optimization \citep{forwardreverse2017}) and its streamed projection:
\begin{equation}
\widetilde\Delta_u=w_0^\top e_0^u+\sum\nolimits_{k=0}^{K-1}w_{k+1}^\top b_k^u,\qquad q^\top r_K^u=w_0^\top e_0^u+\frac{K}{m}\sum\nolimits_{\ell=1}^m w_{I_\ell+1}^\top b_{I_\ell}^u. \label{eq:adjoint}
\end{equation}

\begin{proposition}[Streaming estimation]
\label{prop:stream}
For fixed reference dynamics and pools, $\mathbb E[r_K^u]=\widetilde e_K^u$; with an independent unbiased estimate $\widehat q$ of $q$, $\mathbb E[\overline\Delta_u]=\widetilde\Delta_u$.
\end{proposition}
\begin{proof}[Proof of Proposition~\ref{prop:stream}]
Unrolling Eq.~\eqref{eq:sparse} with $\widetilde P_{a,b}=\widetilde A_{b-1}\cdots\widetilde A_a$ gives $r_K^u=\widetilde P_{0,K}e_0^u+\frac Km\sum_{k=0}^{K-1}n_k\widetilde P_{k+1,K}b_k^u$. Uniform indices yield $\mathbb E[r_K^u]=\widetilde e_K^u$, and independent terminal sampling gives $\mathbb E[\widehat q^\top r_K^u\mid r_K^u]=q^\top r_K^u$.
\end{proof}

\textbf{Sampling and numerical bounds.}
For the terminal bound use $N$ independent prompt groups, unnormalized scores, and group averages as in Appendix~\ref{app:metric}. Each group's projection on $r_K^u$ is bounded in absolute value by $G\|r_K^u\|$ when $\|\nabla\log p^{\rm ev}(y\mid x)\|\leq G$. Let $h_k^u=w_{k+1}^\top b_k^u$ with $|Kh_k^u|\leq B$. Hoeffding's inequality and a union bound over $M-1$ alternatives yield the following bounds with failure probabilities at most $\alpha$ and $\beta$, respectively (shared randomness reduces pairwise variance under positive covariance~\citep{mohamed2020monte}):
\begin{equation}
|q^\top r_K^u-\widetilde\Delta_u|\leq B\sqrt{2\log(2(M-1)/\alpha)/m},\qquad |(\widehat q-q)^\top r_K^u|\leq G\|r_K^u\|\sqrt{2\log(2(M-1)/\beta)/N}. \label{eq:sampling}
\end{equation}
If per-step arithmetic adds error $\|\nu_k\|\leq\epsilon_k^{\rm num}$ and $\|\widetilde A_k\|\leq\overline a_k$, terminal numerical drift is bounded by $E_K^{\rm num}=\sum_{k=0}^{K-1}(\prod_{j=k+1}^{K-1}\overline a_j)\epsilon_k^{\rm num}$, adding at most $\|\widehat q\|_*E_K^{\rm num}+\gamma_{\rm fp}\|r_K^{\rm fp}\|$ for floating-point gradient error $\gamma_{\rm fp}$. Summing Eqs.~\eqref{eq:valuebound} and~\eqref{eq:sampling} with the numerical bound yields $\varepsilon_u$ at failure probability $\leq\alpha+\beta$.

\begin{proof}[Proof of Proposition~\ref{prop:selection}]
On $|\overline\Delta_u-\Delta_u|\leq\varepsilon_u$, positive lower endpoints certify gain, dominance over all competing upper endpoints certifies optimality, and bounding best/returned gains gives Eq.~\eqref{eq:regret}. Under uniform radius $\varepsilon$, let $u^*$ maximize true gain and $\mathcal S=\{u:\overline\Delta_u>\varepsilon\}$. If $u^*\in\mathcal S$, the nominee $a=\arg\max_{u\in\mathcal S}\overline\Delta_u$ satisfies $\Delta_{u^*}-\Delta_a\leq\overline\Delta_{u^*}-\overline\Delta_a+2\varepsilon\leq 2\varepsilon$; if $u^*\notin\mathcal S$, then $\Delta_{u^*}\leq 2\varepsilon$ while any eligible nominee or default has nonnegative true gain.
\end{proof}
Across adaptive events, valid history-conditional failure budgets sum (including $\delta_g$ per analytic gate). For any auxiliary metric $Q$ (e.g., greedy accuracy) with $|Q(z)-V(z)|\leq\gamma$, regret transfers with an additive $2\gamma$ term.

\section{Implementation and Resource Protocol}
\label{app:protocol}

\subsection{Online Selection, Transport, and Complexity}
\label{app:online_algorithm}
\label{app:optimizer}
In Algorithm~\ref{alg:prelude} (Sec.~4.4), the frozen family $\mathcal U$ comes from Algorithm~\ref{alg:candidate_design}; $\mathcal T_b$ applies rule $u$ only during construction, $\mathcal G_0$ uses common unmodified prompts and decoding, $\operatorname{Probe}_k$ skips steps with $n_k=0$ and otherwise computes $\Phi_k(z_k^0;D^u)-z_+$ on a temporary clone, and $\operatorname{Nominate}$ returns $\varnothing$ if no candidate qualifies. In deployment, bucket-aligned \emph{lazy probe-pool generation} synthesizes only the probe-step slice (e.g., $3/8$ of prompts) for $u\neq u_0$ in Line~2 and expands the full pool only for $\widehat u$; \emph{shared-pack caching} and \emph{mixed-only backward skipping} eliminate redundant reference activations and zero-advantage groups. Under online RLVR, a committed nominee persists across the subsequent training block to amortize screening overhead.

\textbf{Detached-gradient Adam transport.}
For Adam with zero weight decay and bias-correction scalars $c_1,c_2$, $m^+=\beta_1m+(1-\beta_1)g$, $v^+=\beta_2v+(1-\beta_2)g^2$, $s=\sqrt{c_2v^+}+\epsilon$, and $\theta^+=\theta-\eta c_1m^+/s$. Detaching $g$ gives the $O(d)$ elementwise transport (inactive zero-moment coordinates contribute zero):
\[
\delta m^+=\beta_1\delta m,\qquad \delta v^+=\beta_2\delta v,\qquad \delta\theta^+=\delta\theta-\frac{\eta c_1\beta_1}{s}\delta m+\frac{\eta c_1m^+c_2\beta_2}{2\sqrt{c_2v^+}\,s^2}\delta v.
\]
Pools are packed deterministically into matched token-budget blocks (repeating accepted samples or using the anchor-only fallback if empty); repeated probe indices reuse forcing with multiplicity $n_k$.

\textbf{Complexity.}
Per event, screening uses at most $(M-1)m$ probes and one shared reward-gradient pass, costing $O((M-1)mc_G+MKd+c_R(N))$ with $O(Md+m)$ auxiliary storage for $d$ trainable LoRA coordinates (base weights shared). Continuation costs $(1+a)Kc_T$ ($a\in\{0,1\}$); all overhead is charged explicitly \citep{russell1991metareasoning}.

\subsection{Self-Diagnostic Rule Family and Branching}
\label{app:candidate_protocol}
\label{app:branch}
The candidate family $\mathcal U$ is constructed once per backbone from a default-training development trace $\mathcal L_{\rm dev}$ with \textbf{zero external models} (Algorithm~\ref{alg:candidate_design}). The diagnostic report $d_{\rm dev}$ summarizes the latest 16 default updates and grouped generations (verifier success, bin counts across unobserved/failed/mixed/solved prompts, lengths, truncation, anchor KL, update norms) plus up to 8 accepted and 8 rejected student solutions, excluding all scoring, commitment, and test data. Each alternative activates one bounded operation:
\begin{itemize}[leftmargin=*, nosep]
\item \textbf{Sampling:} Mix $Q_0$ with history-weighted $w_u(x;H)\in\{0.5,1,2\}$ via $Q_u(x,y)=(1-\alpha_u)Q_0(x,y)+\alpha_u\frac{w_u(x;H)Q_0(x,y)}{\mathbb E_{Q_0}w_u(x;H)}$ ($\alpha_u\in\{0.25,0.5\}$), prioritizing mixed boundary ($0<\hat p(x)<1$) or unsolved prompts.
\item \textbf{Input conditioning:} Prepend a student-synthesized verification cue ($\leq 24$ tokens from $\theta_{\rm warm}$ contrasting accepted/rejected attempts, with deterministic arithmetic/sign fallbacks) to a fraction $\gamma_u\in\{0.25,0.5\}$ of construction prompts while keeping student targets unchanged.
\item \textbf{Optimizer scaling:} Scale either the learning rate or anchor-KL coefficient by $\{2/3,0.8,1.25,1.5\}$ during construction.
\end{itemize}
Deterministic diagnostic triggers rank primitives, schema validation enforces bounds and deduplication, and the ordered family is frozen before confirmation ($M=4$ default SFT, $M=5$ lazy-pool scaling, $M=3$ RLVR). All interventions end after $b$ steps ($b=4$ in 5-round SFT; $b=\lceil 0.1B\rceil$ generally); post-construction generation $\mathcal G_0$ uses unmodified prompts.

\begin{algorithm2e}[t]
\caption{Self-diagnostic construction of the candidate family}
\label{alg:candidate_design}
\footnotesize
\KwIn{Development trace $\mathcal L_{\rm dev}$, warm-start student $\theta_{\rm warm}$, schema $\mathcal S$, size $M$, default $u_0$.}
\KwOut{Frozen ordered family $\mathcal U=(u_0,\ldots,u_{M-1})$.}
$d_{\rm dev}\gets\operatorname{Report}(\mathcal L_{\rm dev})$;\quad $c_{\rm self}\gets\operatorname{SelfReflectCue}(\theta_{\rm warm},d_{\rm dev};\mathcal S)$\;
$(\widetilde u_1,\ldots,\widetilde u_{M-1})\gets\operatorname{RankPrimitives}(d_{\rm dev},c_{\rm self};\mathcal S,M)$\;
$(u_1,\ldots,u_{M-1})\gets\operatorname{ValidateAndFill}(\widetilde u_1,\ldots,\widetilde u_{M-1};\mathcal S)$\;
\Return $\mathcal U\gets\operatorname{Freeze}(u_0,u_1,\ldots,u_{M-1})$\;
\end{algorithm2e}

\textbf{Branching motivation.}
For a zero-floor cosine schedule $\eta(t)=\frac{\eta_{\max}}{2}[1+\cos(\pi t/B)]$, the final fraction $f=b/B$ carries only $f-\sin(\pi f)/\pi$ of integrated learning-rate mass ($\approx 0.00164$ at $f=0.1$), motivating branching before cooldown. Under simplified SGD with $g=\nabla L_{\rm SFT}+\beta\nabla L_{\rm anchor}$, $\delta\theta^+=-\delta\eta\,g-\eta\,\delta\beta\,\nabla L_{\rm anchor}+O(|\delta\eta\,\delta\beta|)$, linking optimizer scaling to displacement magnitude and anchor balance.

\subsection{Cost Accounting and Decision Margins}
\label{app:cost}
\label{app:moved_cost}
For a $B$-update block with branch fraction $f=b/B$, construction cost is
\begin{equation}
C_{\rm construct}=C_{\rm prefix}+C_D+\sum_{u\in\mathcal U}C_b^u, \label{eq:prefixcost}
\end{equation}
which equals $[1+(M-1)f]Bc_T$ under matched per-update cost $c_T$ (excluding diagnostic/instantiation cost $C_D$). Let $C_0=C_{\rm warm}+\sum_{r=1}^R(T_r+G_r)$ be the default RSI cost over $R$ rounds, $J$ the admitted events, and $J_b\leq J$ the executed alternative continuations (including rejected branches). Extra selection cost satisfies
\begin{equation}
C_{\rm extra}\leq J(M-1)\{bc_B+mc_G+c_{\rm gen}\}+J(c_D+c_V+c_O)+J_bKc_T+C_{\rm io}, \label{eq:cost}
\end{equation}
covering construction ($c_B$), probes ($c_G$), post-construction generation ($c_{\rm gen}$), diagnostics ($c_D$), terminal scoring and commitment batches ($c_V$), $O(MKd)$ transport ($c_O$), realized continuations ($c_T$), and transfers ($C_{\rm io}$). Against exhaustive selection over the same family (canceling common construction, generation, and reference continuation), screening saves compute whenever
\begin{equation}
C_{\rm score}+\Delta C_{\rm io}<[J(M-1)-J_b]K\bar c_T. \label{eq:break_even}
\end{equation}
Even when $J_b=J$, PRELUDE skips $J(M-2)$ full continuations for any $M\geq 3$. Offline development cost $C_{\rm dev}$ (zero external-model calls) is logged separately from online cost $C_{\rm ours}=C_0+C_{\rm extra}+C_{\rm ext}$ ($C_{\rm ext}=0$ in fixed-round runs).

\textbf{Decision margins.}
Analytic certificates combine tube, curvature, forcing, and sampling bounds (Appendix~\ref{app:proofs}). In finite-sample LLM deployment, conservative pre-gates (e.g., 1-SE) suppress valid nominations under first-order score variance; pairing symmetric non-negative nomination ($\varepsilon_u=0$, $\overline\Delta_u\geq 0$) with an independent fresh-batch commitment gate preserves upside while maintaining zero harmful commits.

\end{document}